\documentclass[conference,a4paper]{IEEEtran}
\usepackage{cite}
\usepackage{amsmath}
\usepackage{amssymb,amsfonts}
\usepackage{graphicx}
\usepackage{placeins}
\usepackage{textcomp}
\usepackage[hidelinks]{hyperref}
\usepackage{array}
\usepackage{booktabs}
\usepackage{tabularx}

\graphicspath{{images/}}

\newcounter{property}
\newcounter{assumption}
\newcounter{theorem}

\newcommand{\statementref}[2]{\hyperref[#2]{#1~\ref*{#2}}}
\newcommand{\sectionref}[1]{\hyperref[#1]{Section~\ref*{#1}}}
\newcommand{\figref}[1]{\hyperref[#1]{Fig.~\ref*{#1}}}
\newcommand{\tabref}[1]{\hyperref[#1]{Table~\ref*{#1}}}

\def\BibTeX{{\rm B\kern-.05em{\sc i\kern-.025em b}\kern-.08em
T\kern-.1667em\lower.7ex\hbox{E}\kern-.125emX}}

\begin{document}

\title{Event-Triggered Adaptive Neural Dynamic Surface Control with
Butterworth Filtering for Six-DOF Manipulator Tracking}

\author{
\IEEEauthorblockN{
Khac Long Nguyen\IEEEauthorrefmark{1},
An Nguyen Huu\IEEEauthorrefmark{2},
Nhat Dan Nguyen\IEEEauthorrefmark{2},\\
Thuy Vo Thi Cam\IEEEauthorrefmark{3},
Hai Le Xuan\IEEEauthorrefmark{1}
}

\IEEEauthorblockA{
\IEEEauthorrefmark{1}
\textit{International School, Vietnam National University},
Hanoi, Vietnam
}

\IEEEauthorblockA{
\IEEEauthorrefmark{2}
\textit{University of Science, Vietnam National University},
Hanoi, Vietnam
}

\IEEEauthorblockA{
\IEEEauthorrefmark{3}
\textit{School of Electrical and Electronic Engineering,
Hanoi University of Industry},
Hanoi, Vietnam
}

\IEEEauthorblockA{%
    \small
    21070906@vnu.edu.vn, 23001493@hus.edu.vn,
    23001861@hus.edu.vn, thuyvtc@haui.edu.vn\\
    Corresponding author: Hai Le Xuan (hailx@vnu.edu.vn)%
}
}

\maketitle

\begin{abstract}
This paper proposes an event-triggered adaptive neural dynamic surface
control scheme with a second-order Butterworth filter (ET-BF-ANDSC) for trajectory tracking of a six-DOF manipulator under dynamic uncertainties and external disturbances. An adaptive radial basis function neural network (RBFNN) approximates the lumped uncertainty, while the Butterworth filter reduces the amplitude of high-frequency components in the virtual velocity command, avoiding direct differentiation of the original command. The torque command is held between updates, which are triggered when the difference between the candidate and held commands reaches a prescribed threshold. Lyapunov analysis yields sufficient conditions for uniform ultimate boundedness (UUB) and a positive lower bound on inter-event times. In comparative simulations, event-triggered updating reduces the number of torque-command updates by $52.9\%$, with both schemes yielding an all-joint position RMSE of $0.07467\,\mathrm{rad}$ over the disturbed interval. Compared with first-order filtering, Butterworth filtering yields stronger high-frequency attenuation and up to $4.25\%$ lower normalized RMS torque rate, with greater phase lag.
\end{abstract}


\section{Introduction}

Robot manipulators are widely used in automated manufacturing, assembly,
machining, and other tasks requiring high motion accuracy
\cite{dhanda_reviewing_2025,shi_observer-based_2024}.
However, trajectory tracking of multi-DOF manipulators remains challenging
because of nonlinear coupling, parameter variations, unmodeled dynamics,
and external disturbances \cite{shi_observer-based_2024}.
Therefore, achieving accurate trajectory tracking under the lumped uncertainties
remains an important control challenge for six-DOF manipulators.

Recent studies have widely applied dynamic surface control (DSC) to
trajectory tracking of robotic manipulators in the presence of
model uncertainties and disturbances
\cite{gao_neural_2023,yang_adaptive_2026}. DSC avoids the repeated analytical
differentiation that leads to the \textit{explosion of complexity}
in backstepping \cite{swaroop_dynamic_2000}. However, filtering errors, uncertain dynamics, and periodic torque updates may still affect closed-loop performance. These issues motivate a DSC framework incorporating improved filtering, online uncertainty compensation, and event-triggered torque updating.

The first-order low-pass filter (FO-LPF) remains the conventional filtering
structure in DSC and is still widely used in manipulator control
\cite{yang_adaptive_2026}. To improve filtering dynamics, higher-order
command filters have been investigated in DSC and command-filtered control
\cite{tang_command_2024,zhang_command_2022}. In particular,
Zhang \textit{et al.}~\cite{zhang_command_2022} introduced a second-order
filter into an adaptive DSC design for strict-feedback nonlinear systems,
while Butterworth filters have also been adopted in
adaptive nonlinear control \cite{shao_event_2022}.
However, their direct use as the dynamic-surface filter in DSC for a
six-DOF manipulator, together with explicit consideration of the filter
dynamics in the closed-loop analysis, remains insufficiently investigated.

Uncertain manipulator dynamics further motivate the use of online
approximation methods. RBFNNs have been applied to robot manipulators to
compensate for modeling uncertainties
\cite{yang_neural_2021,gao_neural_2023}, and have also been combined
with DSC for uncertainty estimation \cite{gao_neural_2023}.
In parallel, event-triggered control has been investigated to reduce
unnecessary control updates and transmissions
\cite{xu_distributed_2023,sui_event_triggered_2025}.
However, the torque-holding operation between triggering instants introduces
an additional error that must be explicitly considered in the closed-loop
stability analysis.

Existing studies have largely addressed filtering, neural compensation,
and event-triggered updating through separate control architectures.
Their combined influence on the closed-loop error dynamics of DSC for a
six-DOF manipulator has received comparatively less attention.
Therefore, this work develops a Butterworth-filtered adaptive DSC framework
combining RBFNN-based uncertainty compensation with event-triggered torque
updating.

The main contributions of this work are summarized as follows:
\begin{enumerate}
    \item A novel dynamic surface controller for six-DOF trajectory tracking
    that combines a second-order Butterworth filtering, RBFNN compensation, and
    event-triggered torque updates.

    \item A Lyapunov analysis that accounts for filter dynamics and
    torque-holding error, yielding a sufficient condition for uniform
    ultimate boundedness and a conditional lower bound on inter-event
    times.
    
    \item A four-case ablation study shows that event-triggered control reduces torque-command updates by $52.9\%$ relative to periodic control, with comparable tracking RMSE under disturbances.
\end{enumerate}

The remainder of this paper is organized as follows.
\sectionref{sec:system_modeling} presents the system model and preliminaries,
\sectionref{sec:controller_design} develops the proposed controller and
stability analysis, \sectionref{sec:simulation_results} presents the
simulation results, and \sectionref{sec:conclusion} discusses the full paper.

\section{System Modeling and Problem Formulation}
\label{sec:system_modeling}

\subsection{Six-DOF Manipulator System Description}

Consider a fully actuated six-degree-of-freedom manipulator, where
$q,\dot q,\ddot q\in\mathbb{R}^6$ denote the joint position, velocity, and acceleration, respectively.
\begin{equation}
M(q)\ddot q+C(q,\dot q)\dot q+G(q)=\tau ,
\label{eq:nominal_dynamics}
\end{equation}
where $M(q)\in\mathbb{R}^{6\times6}$ is the inertia matrix,
$C(q,\dot q)\in\mathbb{R}^{6\times6}$ contains the Coriolis and
centrifugal terms, $G(q)\in\mathbb{R}^6$ is the gravity vector, and
$\tau\in\mathbb{R}^6$ is the control torque.

\refstepcounter{property}\label{prop:inertia}
\textbf{Property~\theproperty} \cite{sun_trajectory_2022}.
The inertia matrix $M(q)$ is symmetric positive definite and uniformly
bounded; hence, for some $\underline m,\overline m>0$,
\qquad$\underline m I_6\preceq M(q)\preceq\overline m I_6,
\qquad
\|M^{-1}(q)\|\le\frac{1}{\underline m}.$

Let $q_d(t)\in\mathbb{R}^6$ denote the desired trajectory.

\refstepcounter{assumption}\label{ass:reference}
\textbf{Assumption~\theassumption.}
The desired trajectory is sufficiently smooth and bounded, i.e.,
there exist $\bar q_d,\bar{\dot q}_d,\bar{\ddot q}_d>0$ such that
\begin{equation*}
\|q_d\|\le\bar q_d,\qquad
\|\dot q_d\|\le\bar{\dot q}_d,\qquad
\|\ddot q_d\|\le\bar{\ddot q}_d .
\end{equation*}

The control objective is to ensure trajectory tracking while maintaining
bounded closed-loop signals in the presence of model uncertainties and
external disturbances.

\subsection{Model Uncertainties, Disturbances, and RBFNN Approximation}

Let $\Delta M$, $\Delta C$, and $\Delta G$ denote the inertia,
Coriolis, and gravity modeling errors, and let $\tau_d(t)$ be the
external disturbance torque \cite{sun_trajectory_2022}.
With $\chi=[q^T,\dot q^T,\ddot q^T]^T\in\mathbb{R}^{18}$, define
the lumped acceleration-level uncertainty and disturbance as
\[
\begin{aligned}
f(\chi)
    &=-M^{-1}(q)\bigl[
        \Delta M(q)\ddot q
        +\Delta C(q,\dot q)\dot q+\Delta G(q)
      \bigr],\\
w(t)&=M^{-1}(q)\tau_d(t).
\end{aligned}
\]
The uncertain manipulator dynamics are then written as
\begin{equation}
\begin{aligned}
\ddot q
    &=M^{-1}(q)\bigl[\tau-C(q,\dot q)\dot q-G(q)\bigr]\\
    &\quad +f(\chi)+w(t).
\end{aligned}
\label{eq:control_oriented_model}
\end{equation}

\refstepcounter{assumption}\label{ass:disturbance}
\textbf{Assumption~\theassumption.}
The disturbance torque satisfies $\|\tau_d(t)\|\le\bar\tau_d$
for a constant $\bar\tau_d\ge0$.

The RBFNN uses the normalized input $\chi_n=D_\chi^{-1}\chi$,
where $D_\chi$ is a positive diagonal scaling matrix, and
the basis vector $S(\chi)=[s_1(\chi),\ldots,s_N(\chi)]^T$ with
\[
s_j(\chi)=\exp\!\left(-\frac{\|\chi_n-c_j\|^2}{2b_j^2}\right),
\qquad j=1,\ldots,N.
\]
Here, $c_j$ and $b_j>0$ are the center and width of node $j$.
For the chosen finite network, assume that on the compact
regressor domain of interest there is a constant
$W^*\in\mathbb{R}^{N\times6}$ such that
\cite{yang_neural_2021,gao_neural_2023}
\begin{equation}
-f(\chi)=W^{*T}S(\chi)+\epsilon(\chi),
\qquad \|\epsilon(\chi)\|\le\bar\epsilon .
\label{eq:rbfnn_approx}
\end{equation}
Let $\widehat W$ be the weight estimate and
$\widetilde W=W^*-\widehat W$ its estimation error.

\refstepcounter{assumption}\label{ass:weights}
\textbf{Assumption~\theassumption.}
The ideal weights satisfy $\|W^*\|_F\le\bar W$.

\refstepcounter{assumption}\label{ass:regularity}
\textbf{Assumption~\theassumption.}
On the admissible compact operating domain, the actual inertia
satisfies $M(q)+\Delta M(q)\succeq\underline m_a I_6$ for
$\underline m_a>0$. The nominal maps $M,C,G$ are continuously
differentiable with bounded first derivatives, and
$\|C(q,\dot q)\dot q+G(q)\|\le\bar h$. On each continuous-time
flow segment, from the post-update state to the next pre-update
crossing, $\chi$ is absolutely continuous and satisfies
$\|\dot\chi(t)\|\le\bar\chi_1$ almost everywhere, with
$\bar\chi_1$ uniform across segments.

\subsection{Dynamic Surface Filtering and Event-Triggered Preliminaries}

DSC uses dynamic filtering to avoid explicit differentiation of
the virtual command \cite{swaroop_dynamic_2000,zhang_adaptive_2008}.
The second-order Butterworth filter is applied componentwise
\cite{butterworth_theory_1930,vo_thi_stabilisation_2025}:
\begin{equation}
\ddot v_f+\sqrt{2}\omega_f\dot v_f+\omega_f^2v_f
    =\omega_f^2v,\qquad \omega_f>0 .
\label{eq:butterworth}
\end{equation}

Let $\tau_c(t)$ be the candidate torque and $t_k$ the update
instants. The held torque $\tau$ and the torque-holding error
$e_\tau$ are defined as follows
\cite{xu_distributed_2023,sui_event_triggered_2025}:
\begin{equation}
\begin{aligned}
\tau(t)&=\tau_c(t_k^+), \qquad t\in[t_k,t_{k+1}),\\
e_\tau(t)&=\tau_c(t)-\tau(t).
\end{aligned}
\label{eq:etc_zoh}
\end{equation}
The triggering condition is given in
\sectionref{sec:neural_event_trigger}.

\section{Proposed Control Design}
\label{sec:controller_design}

\begin{figure*}[!t]
    \centering
    \includegraphics[width=0.90\textwidth]{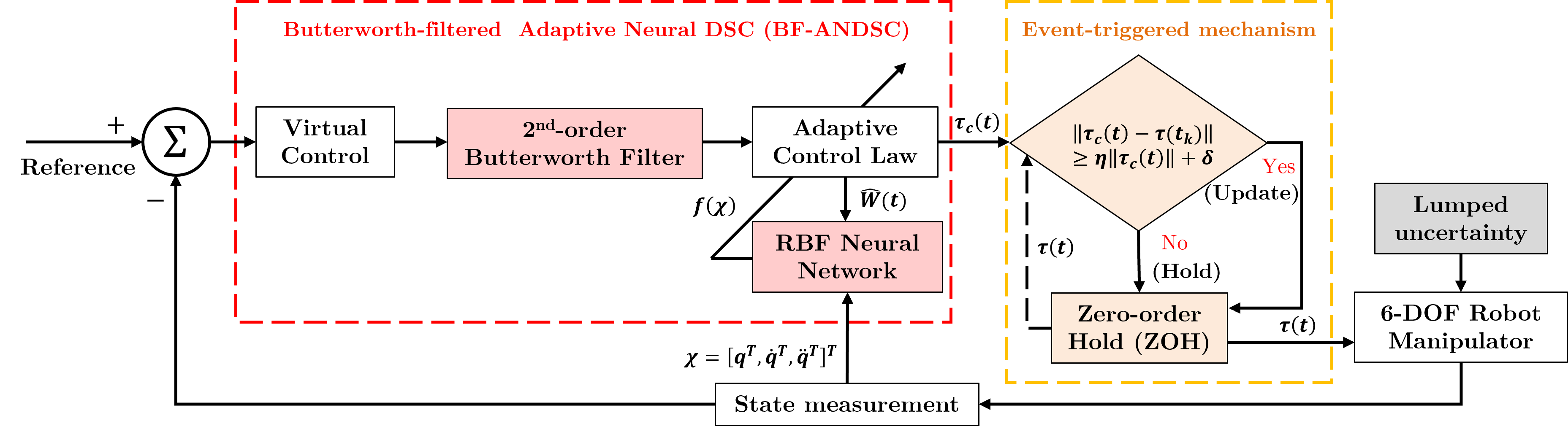}
    \caption{Control strategy diagram of the proposed ET-BF-ANDSC scheme.}
    \label{fig:control_scheme}
\end{figure*}

Based on \eqref{eq:control_oriented_model}, an adaptive DSC scheme
combining Butterworth filtering, RBFNN compensation, and event-triggered
torque updating is developed. The overall architecture is shown in
\figref{fig:control_scheme}.

\subsection{Adaptive Dynamic Surface Controller Design with Butterworth Filtering}

Define the position tracking error and virtual control as
\begin{equation*}
e_1=q-q_d,\qquad
\alpha=\dot q_d-K_1e_1,\qquad K_1=K_1^T>0 .
\end{equation*}
Applying \eqref{eq:butterworth} with $v=\alpha$ and
$v_f=\alpha_f$, define
\begin{equation*}
e_f=\alpha_f-\alpha,\qquad
e_2=\dot q-\alpha_f .
\end{equation*}
The corresponding error dynamics are
\begin{equation}
\dot e_1=-K_1e_1+e_2+e_f .
\label{eq:e1_dynamics}
\end{equation}

The nominal DSC signal is selected as
\begin{equation}
u=\dot\alpha_f-K_2e_2-e_1,
\qquad K_2=K_2^T>0 ,
\label{eq:nominal_control}
\end{equation}
where the term $-e_1$ facilitates cancellation of the
$e_1^Te_2$ cross term in the Lyapunov analysis.

\subsection{Neural Network-Based Uncertainty Approximation and Event-Triggered Mechanism}
\label{sec:neural_event_trigger}

The RBFNN compensation and candidate torque are defined as
$u_c=u+\widehat W^TS(\chi),$
and
\begin{equation}
\tau_c=C(q,\dot q)\dot q+G(q)+M(q)u_c .
\label{eq:candidate_torque}
\end{equation}

The adaptive weight update law is chosen as
\begin{equation}
\dot{\widehat W}
=
-\gamma
\left[
S(\chi)e_2^T+\sigma\widehat W
\right],
\qquad
\gamma>0,\ \sigma>0.
\label{eq:adaptive_law}
\end{equation}

Using the torque-holding mechanism in \eqref{eq:etc_zoh}, the next
triggering instant is defined by
\begin{equation}
t_{k+1}
=\inf\!\left\{
t>t_k:\,
\|e_\tau(t)\|
\ge
\eta\|\tau_c(t)\|+\delta
\right\},
\label{eq:trigger}
\end{equation}
where $0\le\eta<1$ and $\delta>0$. The crossing is evaluated with
the held command in effect before the next reset.

From $e_2=\dot q-\alpha_f$ and
\eqref{eq:control_oriented_model}--\eqref{eq:candidate_torque}, the
second error dynamics become
\begin{equation}
\begin{aligned}
\dot e_2
&=-K_2e_2-e_1-\widetilde W^TS(\chi)\\
&\quad-\epsilon(\chi)+w(t)-M^{-1}(q)e_\tau .
\end{aligned}
\label{eq:e2_dynamics}
\end{equation}

\subsection{Stability and Convergence Analysis}
\label{sec:stability}

Let $\nu_f=\dot\alpha_f/\omega_f$, $z_f=[e_f^T,\nu_f^T]^T$,
and $x=[e_1^T,e_2^T,z_f^T]^T$.
Since $\dot\alpha=\ddot q_d+K_1^2e_1-K_1e_2-K_1e_f$,
\eqref{eq:butterworth}, \eqref{eq:e1_dynamics}, and
\eqref{eq:e2_dynamics} give
\begin{equation}
\dot x=Ax+E[-\widetilde W^TS(\chi)+d_e]+F\ddot q_d,
\label{eq:filter_state}
\end{equation}
where $d_e=-\epsilon(\chi)+M^{-1}(q)(\tau_d-e_\tau)$.
With $I=I_6$, the matrices are
\begin{equation*}
\begin{aligned}
A&=\begin{bmatrix}
-K_1&I&I&0\\
-I&-K_2&0&0\\
-K_1^2&K_1&K_1&\omega_f I\\
0&0&-\omega_f I&-\sqrt{2}\omega_f I
\end{bmatrix},\\
E&=\begin{bmatrix}0&I&0&0\end{bmatrix}^{T},
\qquad
F=\begin{bmatrix}0&0&-I&0\end{bmatrix}^{T}.
\end{aligned}
\end{equation*}
Choose $P=\operatorname{diag}(I,I,P_s)$ with $P_s=P_s^T\succ0$,
and define $Q=-(A^TP+PA)$. For this structure, $PE=E$.
The Lyapunov function is
\begin{equation}
V=\frac12 x^TPx+\frac{1}{2\gamma}\|\widetilde W\|_F^2.
\label{eq:lyapunov}
\end{equation}

\refstepcounter{theorem}\label{thm:uub}
\textbf{Theorem~\thetheorem.}
Consider the continuous-time closed loop under Assumptions~1--4,
initialized with an event at $t_0=0$. Assume the reset is well posed,
satisfies $e_\tau(t_k^+)=0$, and leaves $x$ and $\widehat W$
continuous. Assume solutions can be continued while their variables
remain in the admissible compact domain. Choose $P_s$ so that
$Q\succ0$. Let $\mathcal D_R$ be a compact admissible set containing
the states, regressors, and held commands of all considered
executions up to the first exit from $V<R$. Suppose $0<r<R$ and
$c>0$ satisfy \eqref{eq:Vdot_uub} below. Then, for $V(0)<R$,
$V\le R$ is forward invariant and the solution reaches and remains
in $V\le r$. In particular, $x$ and $\widetilde W$ are uniformly
ultimately bounded for these initial conditions.

\textit{Proof.}
By \eqref{eq:trigger}, the contribution of the holding error satisfies
\begin{equation}
-e_2^TM^{-1}(q)e_\tau
\le
\|M^{-T}(q)e_2\|\,(\eta\|\tau_c\|+\delta)
\label{eq:tau_bound}
\end{equation}
between updates. This retains the inertia-weighted error direction
and the state-dependent candidate torque from
\eqref{eq:candidate_torque}.
In $\dot V$, the term $-e_2^T\widetilde W^TS(\chi)$ cancels
with its counterpart from \eqref{eq:adaptive_law}. Writing
$s_W=\|\widetilde W\|_F$ and using
$\widehat W=W^*-\widetilde W$ gives
$\operatorname{tr}(\widetilde W^T\widehat W)
\le\bar W s_W-s_W^2$.
The disturbance term satisfies
$e_2^TM^{-1}(q)\tau_d\le\bar\tau_d\|M^{-T}(q)e_2\|$.
Consequently, almost everywhere between events,
\begin{equation}
\begin{aligned}
\dot V\le \Phi
={}&-\tfrac12 x^TQx-\sigma s_W^2+\sigma\bar W s_W\\
&+\bar\epsilon\|e_2\|+\bar{\ddot q}_d\|F^TPx\|\\
&+\|M^{-T}(q)e_2\|
   (\bar\tau_d+\eta\|\tau_c\|+\delta).
\end{aligned}
\label{eq:Vdot_bound}
\end{equation}
Here $\Phi$ is evaluated with the candidate torque calculated by
\eqref{eq:candidate_torque} at each admissible point. The sufficient
condition on the Lyapunov annulus is
\begin{equation}
\sup_{\mathcal D_R\,:\,r\le V\le R}\Phi\le-c.
\label{eq:Vdot_uub}
\end{equation}
The domain $\mathcal D_R$ must be checked for the chosen $R$.
In particular, $q=q_d+e_1$ and
$\dot q=\dot q_d-K_1e_1+e_2+e_f$ give position and velocity
envelopes. The bounded Gaussian basis and the bound on
$\widehat W$ from $V\le R$ give a finite candidate-torque envelope
through \eqref{eq:candidate_torque}. The initialized hold retains
commands from this envelope before exit. With the actual inertia
bound in \statementref{Assumption}{ass:regularity}, the actual plant dynamics then provide an
acceleration envelope to check inclusion in the approximation
domain of \eqref{eq:rbfnn_approx}.

Suppose $V$ first reaches $R$ at $t^\star$. If $V$ reaches $r$
on $[0,t^\star]$, integrate $\dot V\le-c$ from its last such
time to $t^\star$. Otherwise integrate from $0$.
In either case, continuity of $V$ and \eqref{eq:Vdot_uub}
give $V(t^\star)\le\max\{V(0),r\}<R$, a contradiction.
The same argument prevents exit from $V\le r$. Denote
$(a)_+=\max\{a,0\}$. If $V(0)>r$, integration until the first
entry into $V\le r$ gives an entry time of at most
$(V(0)-r)_+/c$. The continuation and inter-event arguments
below ensure that this time is available. Since
$V\ge\|e_1\|^2/2$, it follows that
\begin{samepage}
\begin{equation}
\limsup_{t\to\infty}\|e_1(t)\|\le\sqrt{2r}.
\label{eq:uub_bound}
\end{equation}
This completes the proof.\hfill$\square$
\end{samepage}

\noindent\textbf{Exclusion of Zeno Behavior.}
With the acceleration-dependent regressor, the continuous-time
reset is implicit. Let $M_a=M+\Delta M$ and
$h_a=(C+\Delta C)\dot q+G+\Delta G$.
At an event, the reset must satisfy
\begin{equation*}
\begin{aligned}
\tau(t_k^+)&=\tau_c(t_k^+),\\
\ddot q(t_k^+)&=M_a^{-1}(q(t_k))
  [\tau(t_k^+)+\tau_d(t_k^+)-h_a(t_k)] ,
\end{aligned}
\end{equation*}
where the candidate in the first line uses $\ddot q(t_k^+)$
from the second line. \statementref{Theorem}{thm:uub} assumes that this
reset is well posed. This gives $e_\tau(t_k^+)=0$.
Under \statementref{Assumption}{ass:regularity}, $\chi$ and the candidate torque are absolutely
continuous on each inter-event flow segment after the reset.
On the admissible compact domain, the bounds on the plant maps,
$\dot\chi$, the filter dynamics, and \eqref{eq:adaptive_law} give
a uniform bound $\|\dot\tau_c\|\le L_\tau$ almost everywhere,
for some $L_\tau>0$ independent of $k$. Indeed, the Gaussian
basis has bounded derivatives on that domain, and differentiating
\eqref{eq:candidate_torque} involves only the bounded model
derivatives and $\dot u_c$.
Thus, on each such segment,
$\|e_\tau(t)\|\le L_\tau(t-t_k)$.
At a finite threshold crossing before the next reset, the
holding error norm is at least $\delta$, so
\begin{equation}
t_{k+1}-t_k\ge\frac{\delta}{L_\tau}>0 .
\label{eq:zeno_bound}
\end{equation}
The bound is uniform on the admissible domain and precludes event
accumulation there. Together with the continuation hypothesis and
the first-exit argument, it gives forward completeness of the
considered executions. In the sampled implementation, events are
checked on the sampling grid and distinct updates are separated
by at least $T_s$.

\section{Simulation Validation}
\label{sec:simulation_results}

\subsection{Simulation Setup}
\label{sec:simulation_setup}
To evaluate the effectiveness of the proposed controller, comparative simulations are conducted on a six-DOF UR5-based manipulator model, simulated in MATLAB/Simulink R2025b. The Denavit--Hartenberg (DH) parameters and other robot parameters shown in \tabref{tab:robot_parameters}  \cite{ur5_dh_parameters}.

\begin{table}[!t]
    \caption{Robotic Manipulator Parameters}
    \label{tab:robot_parameters}
    \centering
    \footnotesize
    \setlength{\tabcolsep}{3pt}
    \renewcommand{\arraystretch}{1.15}
    \begin{tabular}{@{}
        >{\centering\arraybackslash}m{0.16\columnwidth}
        >{\centering\arraybackslash}m{0.27\columnwidth}
        >{\raggedright\arraybackslash}m{0.50\columnwidth}
    @{}}
        \hline
        \multicolumn{1}{c}{Parameter} & \multicolumn{1}{c}{Description} & \multicolumn{1}{c}{Value} \\
        \hline
        $m_i$ & Nominal link mass 
            & $[3.7000,\,8.3930,\,2.3300,$\newline
              $1.2190,\,1.2190,\,0.1879]$ (kg)\\
        $a_i$ & DH link length 
            & $[0,\,-0.425,\,-0.39225,\,0,\,0,\,0]$ (m) \\
        $d_i$ & DH link offset 
            & $[0.089159,\,0,\,0,$\newline
              $0.10915,\,0.09465,\,0.08230]$ (m)\\
        $\alpha_i$ & DH link twist 
            & $[\pi/2,\,0,\,0,\,\pi/2,\,-\pi/2,\,0]$ (rad)\\
        $I_{xx,i}$,\newline $I_{yy,i}$
            & Link inertias\newline 
            & $[10.27,\,226.89,\,49.56,$\newline
              $4.43,\,4.43,\,0.06]$ ($10^{-3}\,\mathrm{kg\,m^2}$)\\
        $I_{zz,i}$
            & Link inertia\newline 
            & $[6.66,\,15.11,\,4.74,$\newline
              $2.96,\,2.96,\,0.03]$ ($10^{-3}\,\mathrm{kg\,m^2}$)\\
        \hline
    \end{tabular}
\end{table}

Each run lasts $10\,\mathrm{s}$ with a controller sampling period
of $T_s=2\,\mathrm{ms}$. The initial joint positions and velocities are
\[
    q(0)=[0.2,\,-2.0,\,-1.5,\,2.5,\,3.0,\,-1.0]^T\,\mathrm{rad},
    \qquad \dot q(0)=\mathbf{0}.
\]
The reference trajectory for joint $j$ is
$q_{d,j}(t)=A_j e^{-0.18t}\sin(\omega_j t+\phi_j)$, with
\[
\begin{aligned}
    A &= [1.2,\,1.0,\,1.0,\,1.0,\,0.8,\,0.8]^T\,\mathrm{rad},\\
    \omega &= [0.7,\,0.5,\,0.5,\,0.8,\,0.8,\,1.0]^T\,\mathrm{rad/s},\\
    \phi &= [0,\,\pi/6,\,\pi/5,\,\pi/4,\,\pi/7,\,\pi/8]^T\,\mathrm{rad}.
\end{aligned}
\]
The applied torques are limited symmetrically, with joint-wise
magnitudes of $[150,\,150,\,150,\,28,\,28,\,28]^T\,\mathrm{N\,m}$.

Four controller configurations are evaluated under the same plant,
reference trajectories, initial conditions, and disturbance
levels. C1 uses baseline dynamic surface control (DSC) with a
first-order low-pass filter (FO-LPF). C2 adds adaptive RBFNN
compensation (ANDSC). C3 replaces FO-LPF in C2 with a second-order
Butterworth filter (BF-ANDSC). C4 adds event-triggered mechanism
to C3 (ET-BF-ANDSC). C1--C3 update the torque command at every sample.
C4 evaluates the trigger at every sample and holds the previous
command between updates. \tabref{tab:simulation_parameters} lists the controller parameters.

\begin{table}[!t]
    \caption{Controller Design Parameters}
    \label{tab:simulation_parameters}
    \centering
    \footnotesize
    \setlength{\tabcolsep}{3pt}
    \renewcommand{\arraystretch}{1.15}
    \begin{tabular}{@{}l p{0.46\columnwidth} l@{}}
        \hline
        \multicolumn{1}{c}{Parameter} & \multicolumn{1}{c}{Description} & \multicolumn{1}{c}{Value} \\
        \hline
        $K_1$ & Position-error feedback gain matrix
            & $\operatorname{diag}(8,8,8,10,10,10)$ \\
        $K_2$ & Second-surface feedback gain matrix
            & $\operatorname{diag}(24,24,24,20,20,32)$ \\
        $f_c$ & Nominal filter cutoff frequency
            & $25\,\mathrm{Hz}$ \\
        $N$ & Number of RBF nodes & $25$ \\
        $b_j$ & Gaussian basis-function width & $1.6$ \\
        $\gamma$ & RBFNN adaptation gain & $50$ \\
        $\sigma$ & Leakage coefficient in the adaptive law & $0.01$ \\
        $\eta$ & Relative event-trigger threshold coefficient & $0.001$ \\
        $\delta$ & Absolute event-trigger threshold & $0.02\,\mathrm{N\,m}$ \\
        \hline
    \end{tabular}
\end{table}

The comparison between C1 and C2 evaluates neural compensation,
the comparison between C2 and C3 evaluates the filter choice, and
the comparison between C3 and C4 evaluates event-triggered updating.
The RBFNN parameters apply to C2--C4, while the event-trigger
parameters apply only to C4.

The external disturbance torques applied to the six joints consists of four
different levels: no external disturbance over $0$--$2\,\mathrm{s}$,
a step disturbance over $2$--$4\,\mathrm{s}$, a harmonic disturbance
over $4$--$7\,\mathrm{s}$, and a harmonic disturbance with a bounded
random component over $7$--$10\,\mathrm{s}$.

\subsection{Results and Analysis}
\label{sec:results_analysis}

\subsubsection{Torque-Update Efficiency}
\label{sec:torque_update_efficiency}

\begin{figure}[!t]
    \centering
    \includegraphics[width=0.76\linewidth]{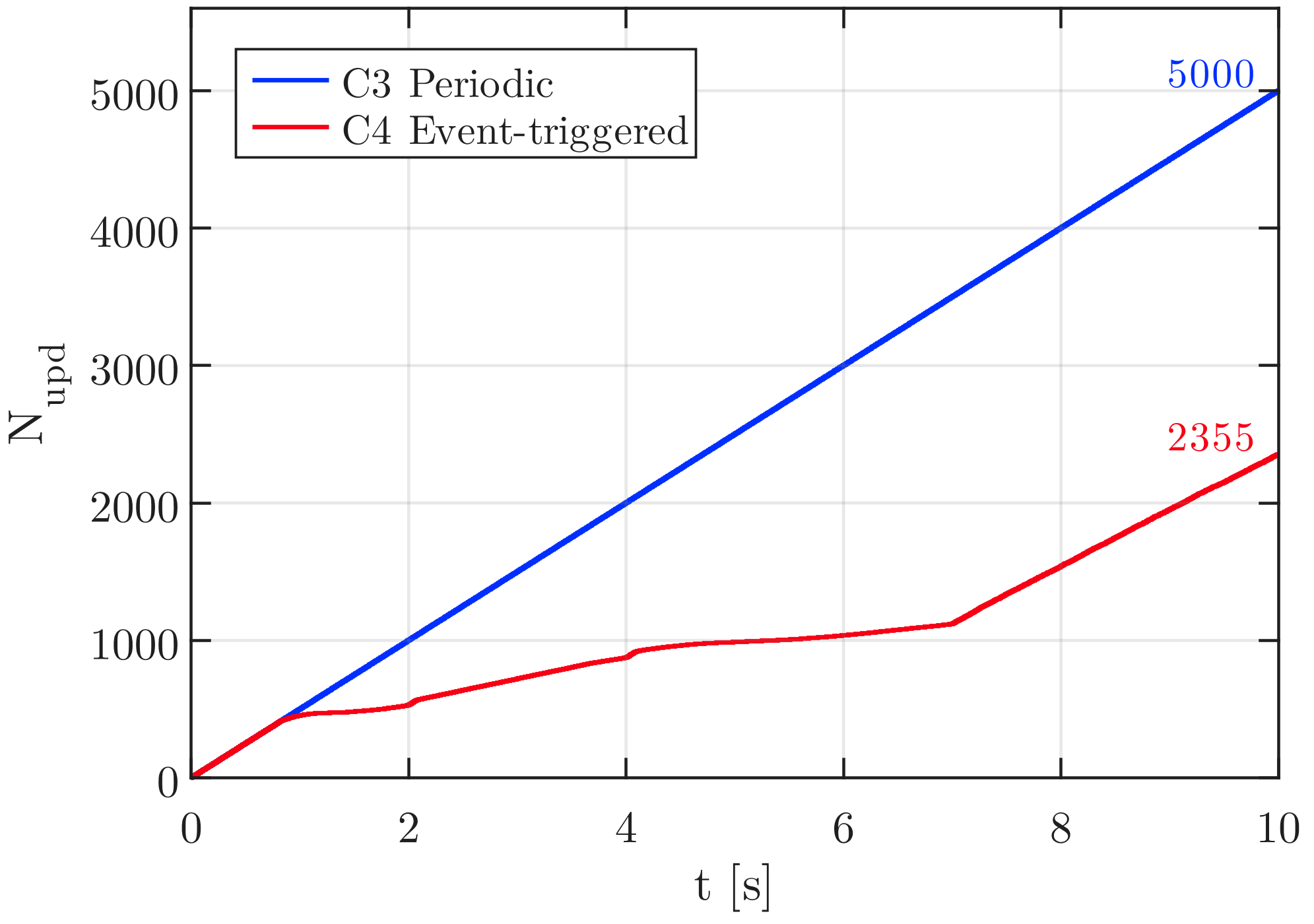}
    \par{\scriptsize (a)\par}
    \smallskip
    \includegraphics[width=\linewidth]{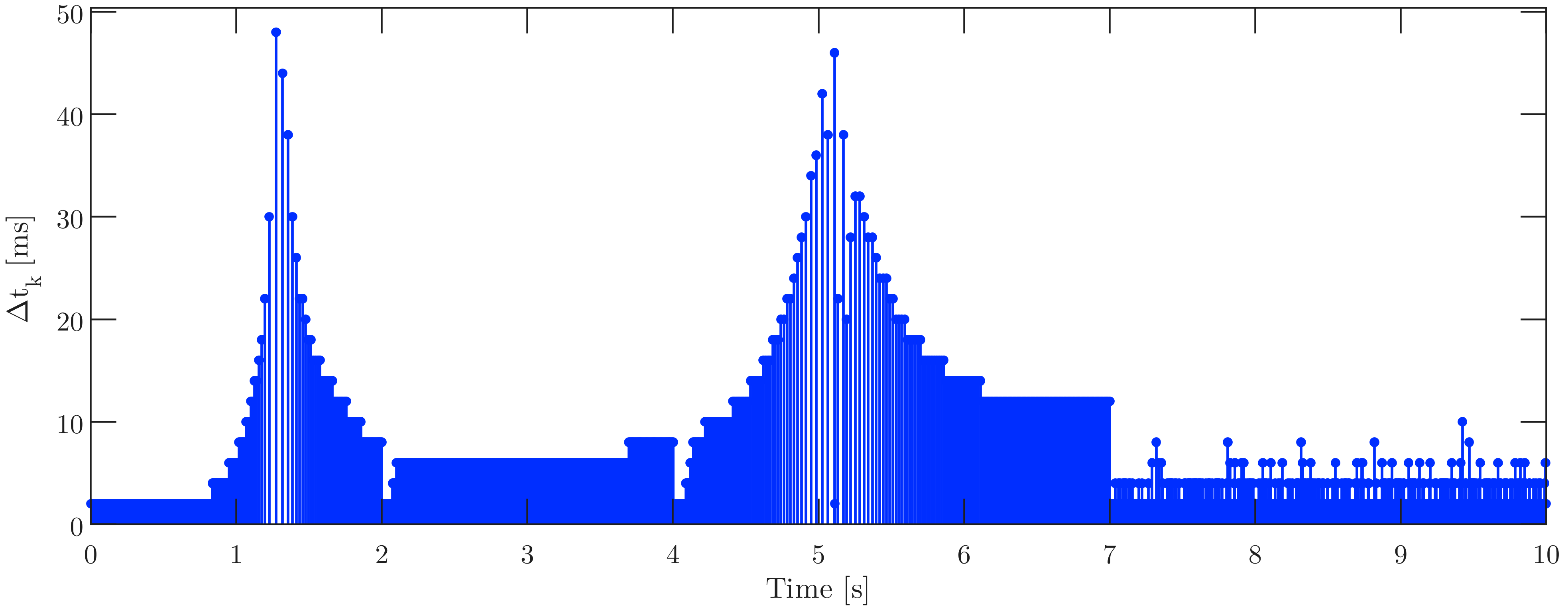}
    \par{\scriptsize (b)\par}
    \caption{Torque-command updating. (a) Cumulative updates for
    C3 and C4. (b) Inter-event intervals of C4.}
    \label{fig:torque_updates}
\end{figure}

As shown in \figref{fig:torque_updates}(a), C4 reduces the number of torque-command updates from 5,000 to 2,355 ($52.9\%$) relative to periodic C3 over $[0,10)\,\mathrm{s}$. The corresponding all-joint
position RMSE over $[2,10)\,\mathrm{s}$ is $0.07467\,\mathrm{rad}$
for both cases at the precision reported in \tabref{tab:rmse}.
Thus, C4 maintains comparable tracking accuracy with fewer
command updates in this run.

\begin{table}[!t]
    \caption{Position-Tracking RMSE (rad)}
    \label{tab:rmse}
    \centering
    \footnotesize
    \setlength{\tabcolsep}{5pt}
    \renewcommand{\arraystretch}{1.08}

    \begin{tabularx}{0.95\linewidth}{@{}l *{3}{>{\centering\arraybackslash}X}@{}}
    \toprule
    \multicolumn{1}{c}{\shortstack[t]{Case}} & \shortstack[t]{All joints\\$[0,10]$~s}
         & \shortstack[t]{All joints\\$[2,10)$~s}
         & \shortstack[t]{J6\\$[7,10)$~s} \\
    \midrule
    C1 & 0.26367 & 0.08569 & 0.13004 \\
    C2 & 0.26094 & 0.07455 & 0.12359 \\
    C3 & 0.26137 & 0.07467 & 0.12351 \\
    C4 & 0.26137 & 0.07467 & 0.12354 \\
    \bottomrule
    \end{tabularx}
\end{table}

As shown in \tabref{tab:paired_effects}, the update reduction is $83.73\%$ during the harmonic level and
$17.53\%$ in the final level.
\figref{fig:torque_updates}(a)--(b) show that after the random
disturbance component is introduced at $t=7\,\mathrm{s}$, the
inter-event intervals shorten and the cumulative update count
rises faster. The observed intervals range from $2$ to $48\,\mathrm{ms}$.
C4 checks the trigger every $2\,\mathrm{ms}$, so the reported
reduction refers to torque-command updates.

\subsubsection{Tracking Performance Under Disturbances}
\label{sec:tracking_under_disturbances}

\begin{figure}[!t]
    \centering
    \includegraphics[width=\linewidth]{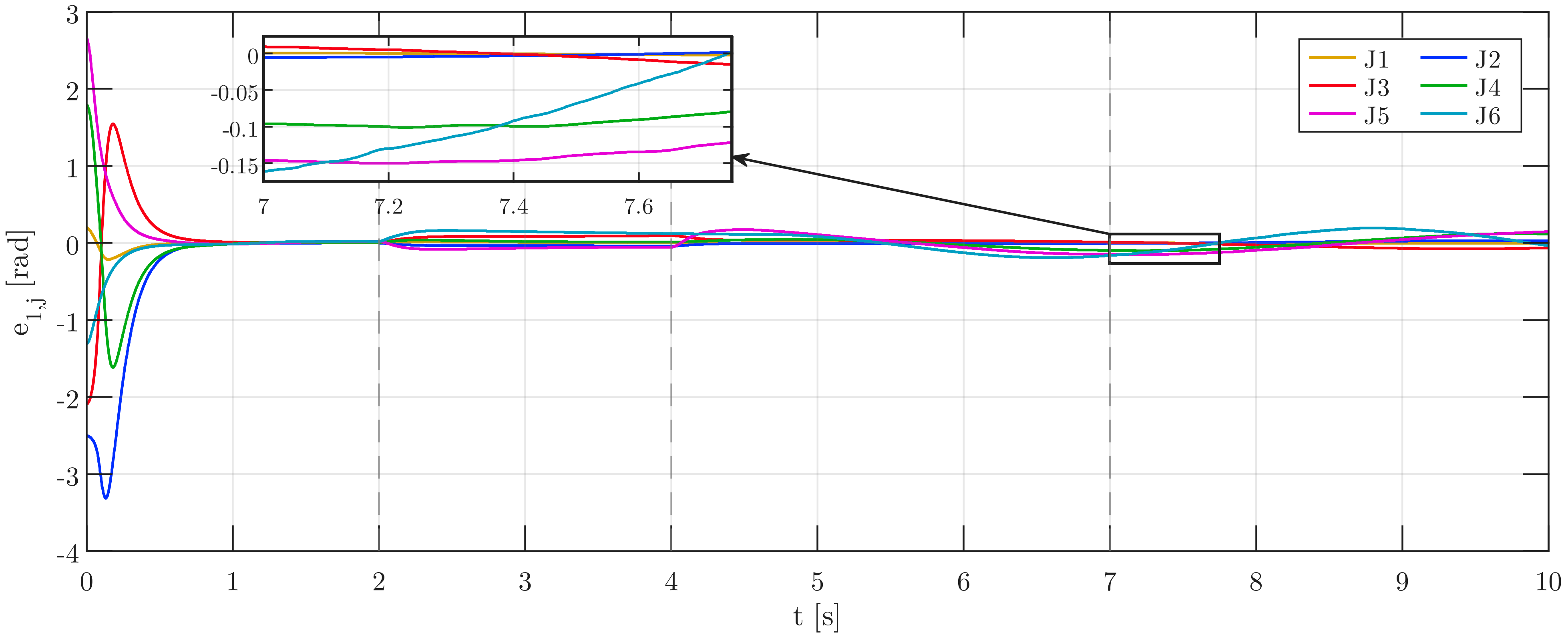}
    \par{\scriptsize (a)\par}
    \smallskip
    \includegraphics[width=\linewidth]{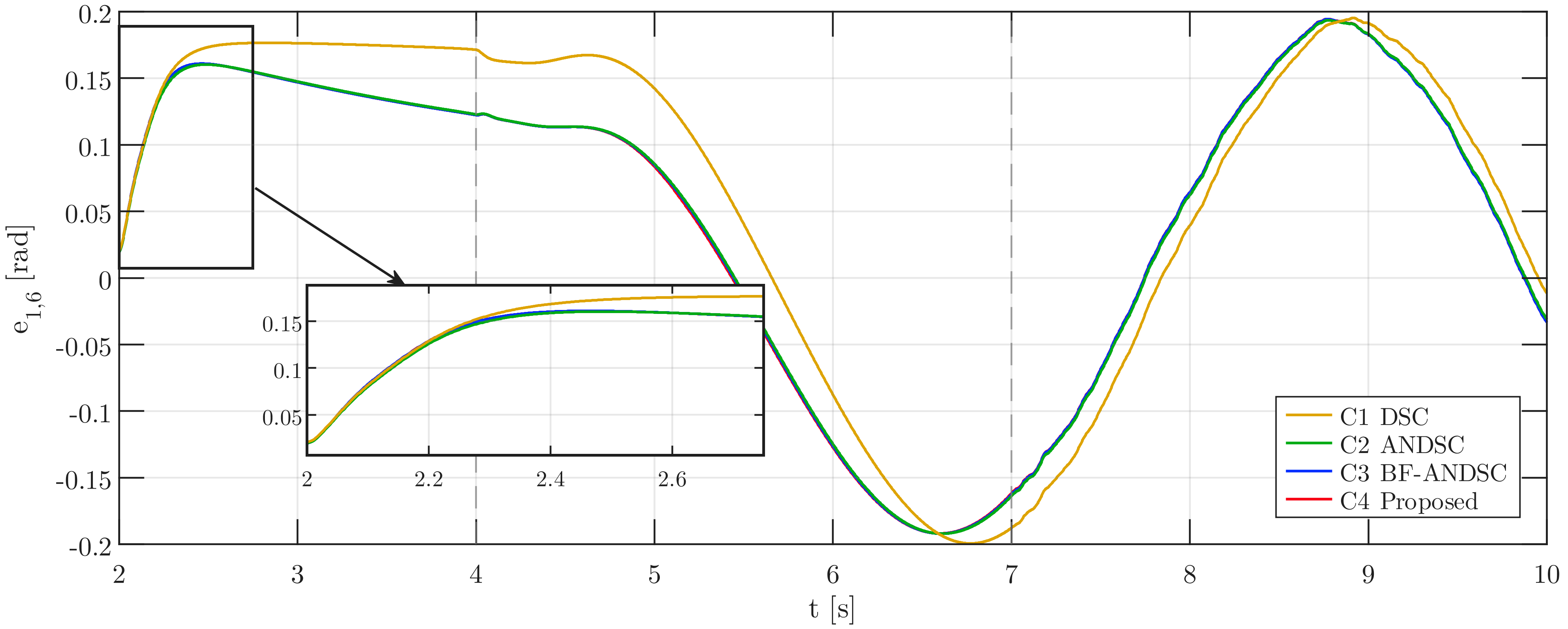}
    \par{\scriptsize (b)\par}
    \caption{Position-tracking errors. (a) J1--J6 under C4.
    (b) J6 under C1--C4.}
    \label{fig:c4_joint_response}
\end{figure}

The largest tracking errors under C4 occur at startup and
decrease before the step disturbance is applied at
$t=2\,\mathrm{s}$ (\figref{fig:c4_joint_response}(a)).
The J6 comparison in \figref{fig:c4_joint_response}(b) highlights
the response to this transition. C1 reaches a larger first error
peak, while the C2--C4 responses remain close to one another.

Over the disturbed interval $[2,10)\,\mathrm{s}$, the all-joint
RMSE decreases from $0.08569\,\mathrm{rad}$ in C1 to
$0.07455\,\mathrm{rad}$ in C2, a reduction of $13.0\%$ with RBFNN
compensation (\tabref{tab:rmse}). Including the startup transient
in the evaluation gives a full-run reduction of about $1.0\%$.
The level-wise results in \tabref{tab:paired_effects} show that
C2 reduces the RMSE in all three disturbed levels, with the
largest reduction during the step disturbance ($17.96\%$) and the
smallest during the harmonic-plus-random disturbance ($9.82\%$).

\begin{table}[!t]
    \caption{Paired Effects by Disturbance Level}
    \label{tab:paired_effects}
    \centering
    \footnotesize
    \setlength{\tabcolsep}{3pt}
    \renewcommand{\arraystretch}{1.10}
    \begin{tabular*}{\columnwidth}{@{\extracolsep{\fill}}llrrr@{}}
        \toprule
        \multicolumn{1}{c}{Pair}
        & \multicolumn{1}{c}{Metric}
        & \multicolumn{1}{c}{%
            \begin{tabular}[c]{@{}c@{}}
                Step \\ $[2,4)$ s
            \end{tabular}}
        & \multicolumn{1}{c}{%
            \begin{tabular}[c]{@{}c@{}}
                Harmonic \\ $[4,7)$ s
            \end{tabular}}
        & \multicolumn{1}{c@{}}{%
            \begin{tabular}[c]{@{}c@{}}
                Harmonic + random \\ $[7,10)$ s
            \end{tabular}} \\
        \midrule
        C1$\to$C2 & RMSE reduction (\%)
            & 17.96 & 12.81 & 9.82 \\
        C2$\to$C3 & RMSE change (mrad)
            & $+0.160$ & $+0.238$ & $\approx 0$ \\
                  & Torque-rate change (\%)
            & $-4.25$ & $-0.30$ & $-0.46$ \\
        C3$\to$C4 & Update reduction (\%)
            & 65.40 & 83.73 & 17.53 \\
        \bottomrule
    \end{tabular*}
\end{table}

\subsubsection{Effect of Butterworth Filtering}
\label{sec:butterworth_filter_effect}

\begin{figure}[!t]
    \centering
    \includegraphics[width=0.88\linewidth]{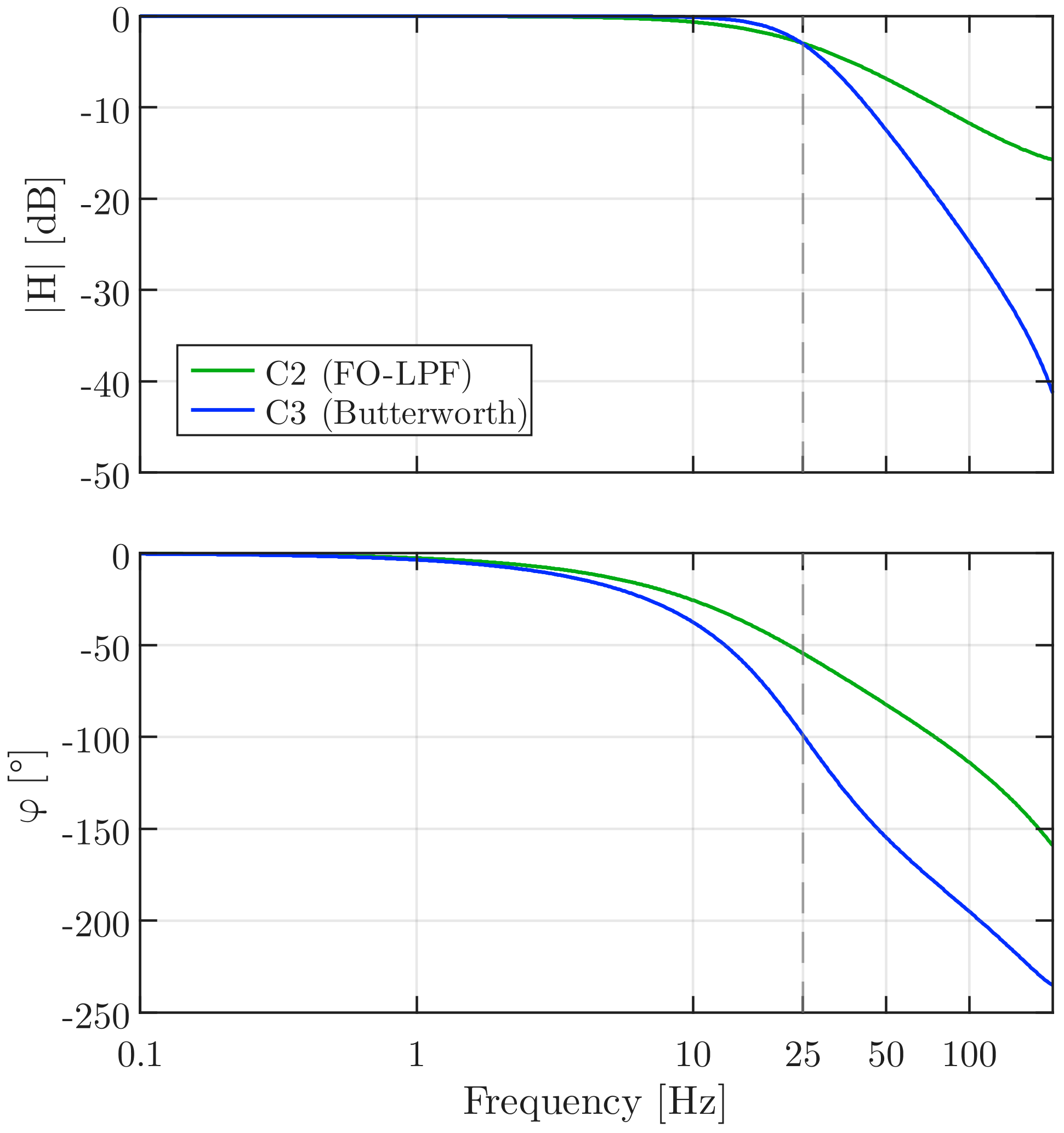}
    \caption{Frequency responses of the FO-LPF (C2)
    and Butterworth filter (C3).}
    \label{fig:filter_comparison}
\end{figure}

\begin{figure}[!t]
    \centering
    \includegraphics[width=\linewidth]{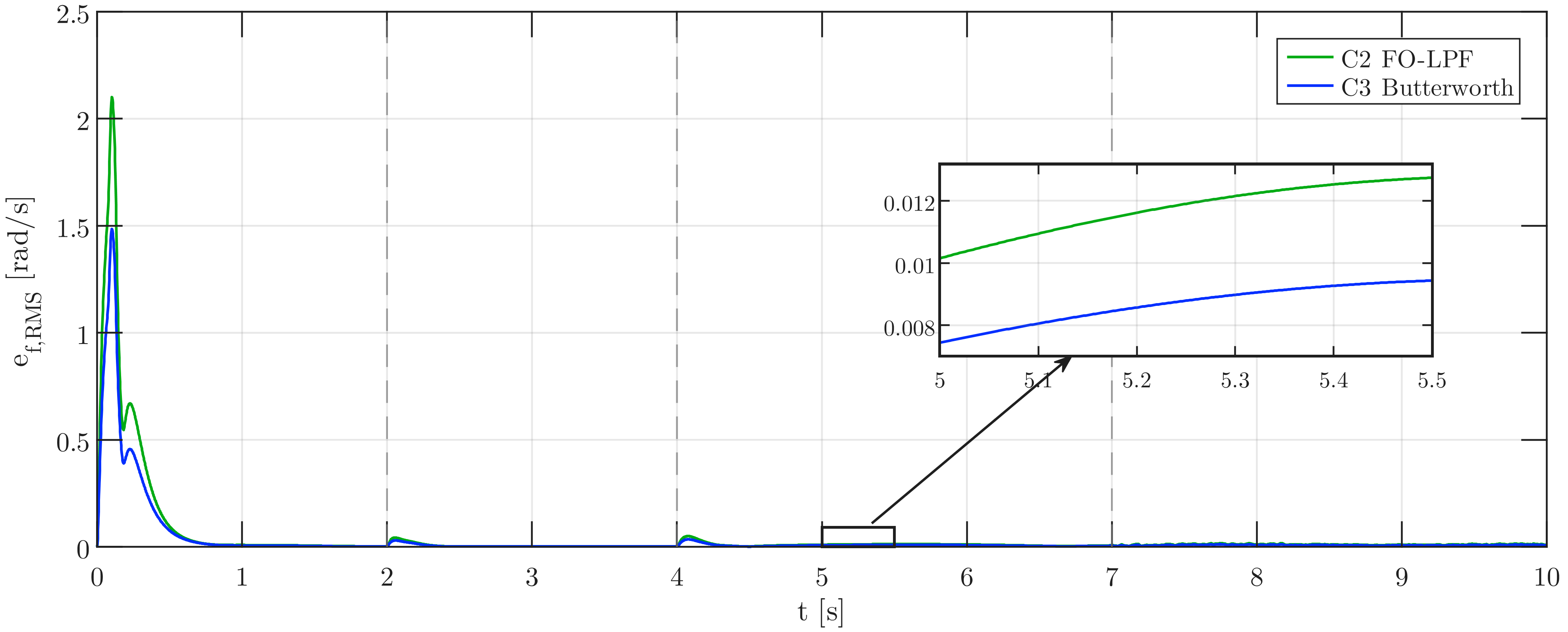}
    \caption{Six-joint RMS filter error for C2 and C3.}
    \label{fig:filter_error}
\end{figure}

At the same nominal cutoff of $25\,\mathrm{Hz}$, the Butterworth
filter provides $5.6$ and $13.0\,\mathrm{dB}$ more attenuation
than the FO-LPF at $50$ and $100\,\mathrm{Hz}$, respectively,
with greater phase lag (\figref{fig:filter_comparison}). After
the step disturbance, the six-joint RMS filter error peaks at
$0.0297\,\mathrm{rad/s}$ for C3, compared with
$0.0426\,\mathrm{rad/s}$ for C2
(\figref{fig:filter_error}). In closed loop, C3 reduces the
normalized RMS torque rate by up to $4.25\%$, while the
position-tracking RMSE changes by at most $0.24\,\mathrm{mrad}$
relative to C2 across the tested stages
(\tabref{tab:paired_effects}). Thus, Butterworth filtering provides
stronger high-frequency attenuation and a modest reduction in
torque variation, with little change in position-tracking accuracy.
Despite its greater phase lag, C3 exhibits a smaller transient
filter-error peak in this simulation.

\FloatBarrier

\section{Conclusion}
\label{sec:conclusion}
This paper developed an ET-BF-ANDSC scheme for trajectory tracking of a six-DOF manipulator under dynamic uncertainties and external disturbances. The Lyapunov analysis established sufficient conditions for uniform ultimate boundedness and a positive lower bound on continuous-time inter-event intervals on the admissible domain. In the $10\,\mathrm{s}$ simulation, event-triggered updating reduced
the number of torque-command updates from $5{,}000$ to $2{,}355$
($52.9\%$). The periodic and event-triggered schemes both achieved
an all-joint position RMSE of $0.07467\,\mathrm{rad}$ over the
disturbed interval at the reported precision. Adding RBFNN
compensation reduced the RMSE by $13.0\%$ over the same interval
relative to baseline DSC. Compared with first-order filtering,
Butterworth filtering provided stronger high-frequency attenuation
with greater phase lag, and reduced the normalized RMS torque rate
by up to $4.25\%$ across the tested stages, with little change in
tracking RMSE. Future work will evaluate the controller on a physical
manipulator and investigate practical joint-acceleration estimation.

\end{document}